\documentclass[lettersize,journal]{IEEEtran}
\usepackage{amsmath,amsfonts}
\usepackage{algorithmic}
\usepackage{algorithm}
\usepackage{array}
\usepackage[caption=false,font=normalsize,labelfont=sf,textfont=sf]{subfig}
\usepackage{textcomp}
\usepackage{siunitx}
\usepackage{stfloats}
\usepackage{enumitem}
\usepackage{makecell}
\usepackage{diagbox}
\usepackage{url}
\usepackage{bm}
\usepackage{verbatim}
\usepackage{graphicx}
\usepackage{multirow}
\usepackage{booktabs}
\usepackage[table]{xcolor} 
\usepackage{cite}
\usepackage[colorlinks=true,
            linkcolor=blue,
            citecolor=blue,
            urlcolor=blue]{hyperref}
            
\usepackage{cleveref}
\usepackage{etoolbox}

\AtBeginEnvironment{table}{%
  \hypersetup{citecolor=black}%
}
\newcommand{\tablecite}[1]{%
  {\hypersetup{citecolor=black}\cite{#1}}%
}
\usepackage{pifont}
\usepackage{threeparttable}
\begin{document}

\title{Beyond Motion Style Similarity: Camera Motion Plagiarism Detection and Localization in Generative Videos}

\author{Chengguo Zhang, Ping Ping, Zhiying Zhu, Zhenxing Qian
        % <-this % stops a space
\thanks{This work was supported by Natural Science Foundation of Jiangsu Province (Grants No.BK20262167), National Natural Science Foundation of China 62402182, and Fundamental Research Funds for the Central Universities under Grant B260201918.}
\thanks{Chengguo Zhang, Ping Ping, and Zhiying Zhu are with the College of Computer Science and Software Engineering, Hohai University, Nanjing 210098, China. (E-mail: zhchguo335@163.com; pingpingnjust@163.com; zyzhu@hhu.edu.cn)}
\thanks{Zhenxing Qian is with the College of Computer Science and Artificial Intelligence, Fudan University, Shanghai 200433, China (e-mail: zxqian@fudan.edu.cn).}
}

% The paper headers
\markboth{Journal of \LaTeX\ Class Files,~Vol.~14, No.~8, August~2021}%
{Shell \MakeLowercase{\textit{et al.}}: A Sample Article Using IEEEtran.cls for IEEE Journals}

\IEEEpubid{0000--0000/00\$00.00~\copyright~2021 IEEE}
% Remember, if you use this you must call \IEEEpubidadjcol in the second
% column for its text to clear the IEEEpubid mark.

\maketitle

\begin{abstract}
Camera motion is a fundamental technique in filmmaking and video production that conveys the artistic intent of creators, yet remains an overlooked high-value copyright asset. With the rapid development of generative video models, distinctive camera motions can now be easily reproduced through simple prompts, raising new concerns about camera motion plagiarism. However, CineGuard, the first method for camera motion plagiarism detection, still suffers from an unclear plagiarism criterion, limited motion representation, and inadequate temporal localization. To address these limitations, we extend CineGuard in three aspects. First, the original method mainly groups camera motions based on style similarity, we therefore adopt a stricter plagiarism criterion that further considers motion direction, speed, and trajectory. Second, we augment its original motion representation, which combines optical flow and vorticity, with divergence to more comprehensively characterize translation, rotation, and zoom motions. Third, we extend the original global detection to temporal localization, enabling precise identification of reused motion segments. To support these extensions, we further expand CineFlow dataset into CineFlow++, providing pairwise samples of varying difficulty together with temporal annotations. Extensive experiments across diverse open-source and closed-source video generation models demonstrate the effectiveness and generalization of our method in both plagiarism detection and temporal localization. Code is available at https://github.com/charles335cs/CineGuard++
\end{abstract}

\begin{IEEEkeywords}
Camera motion, Generative video, Video representation, Video forensics, Copyright protection.
\end{IEEEkeywords}

\section{Introduction}
\label{sec:introduction}
Camera motion not only shapes the viewer’s perspective but also conveys the director’s creative intent. In professional filmmaking, distinctive camera movements, such as the dolly zoom, bullet time, and FPV drone shots, often serve as signatures of a director’s visual style. Reproducing such motion in the physical world can be costly, requiring specialized equipment, such as robotic arms and stabilizers, as well as  professional expertise. Therefore, camera motion should be regarded not merely as a change of viewpoint, but as a valuable creative asset in its own right.

However, recent advances in generative video models \cite{sora} \cite{veo3} \cite{wan2.2} \cite{hunyuanvideo} have made sophisticated camera motion much easier to reproduce. With only a short prompt, users can imitate iconic camera motion, such as the bullet time in \textit{The Matrix} or the dolly zoom in \textit{Vertigo}, while freely altering the characters and scenes. This makes it difficult for creators to protect camera motions developed through creative effort. More importantly, existing video forensics \cite{ISTVT} \cite{TMM3} \cite{PHA-NAS} \cite{DFGaze} \cite{tdsc-deepfake} and watermarking methods \cite{VIDEOSHIELD} \cite{TMM4} \cite{lvmark} mainly target video content, including objects and identities. In contrast, camera motion is a dynamic attribute that may remain similar even when the underlying video content changes substantially. Consequently, existing methods are often ineffective against camera motion imitation, leaving the protection of such assets as an important and underexplored problem in multimedia forensics.

\begin{figure}[t]
\centering
\includegraphics[width=\columnwidth]{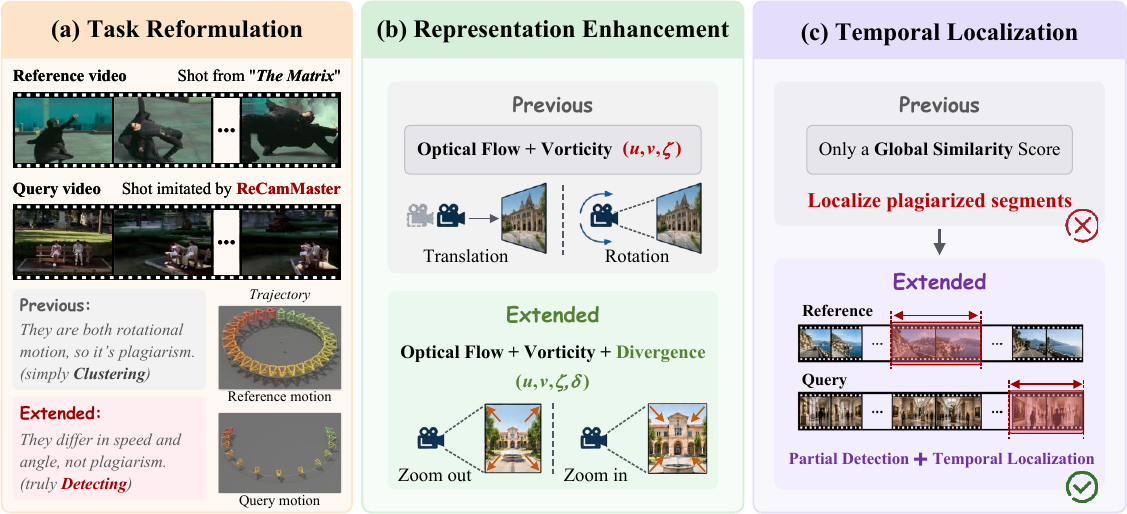}
\caption{Comparison between our previous work and the present study: (a) refined camera motion plagiarism criterion, (b) divergence-augmented motion representation, and (c) temporal localization of partial plagiarism. The camera trajectories in (a) are extracted using GenDoP \cite{GenDoP}.}
\label{extension}
\end{figure}

Recently, Zhang et al. \cite{cineguard} introduced CineFlow, the first dedicated benchmark for camera motion analysis, which disentangles camera motion from video content. Based on CineFlow, they further proposed CineGuard, a dedicated motion plagiarism detection method that enhances conventional optical flow representations with vorticity. Their results demonstrated that camera motion similarity remains detectable despite substantial changes in visual content.

\IEEEpubidadjcol

However, CineGuard still has three limitations. \ding{182} Unclear plagiarism criterion. As acknowledged in their study, CineGuard mainly relies on camera motion similarity to detect plagiarism, but it may confuse copied motion with videos that merely share a similar motion style. Such videos should not be considered plagiarized when their motion directions, speeds, or trajectories differ substantially. \ding{183} Limited motion representation. Although the introduction of vorticity effectively captures rotational camera motion, it provides limited discrimination for zooming motions. \ding{184} Inadequate temporal localization. Zhang et al. encode each video into a single global embedding and produce only a similarity score, making it difficult to detect partial plagiarism or provide interpretable forensic evidence.

To address these limitations, we extend CineGuard in three aspects. At the task level, we formulate plagiarism detection as a pairwise verification problem rather than simple motion similarity comparison. The goal is to distinguish true motion plagiarism from shared motion styles. The detector is trained with hard negative pairs that share similar motion styles but differ substantially in direction, speed, or trajectory, encouraging the model to capture fine-grained discrimination. At the representation level, we augment optical flow and vorticity with divergence to construct a more comprehensive differential motion representation that better characterizes translational and zooming camera motion. Finally, we replace global clip comparison with segment-level temporal matching, which not only detects partial plagiarism but also localizes the corresponding intervals in both videos, providing interpretable temporal evidence for the plagiarism decision.

This paper is an enhanced version of our conference paper \cite{cineguard}. The contributions of this paper are summarized below:

\begin{itemize}
\item We reformulate camera motion plagiarism by considering motion direction, speed, and trajectory, enabling more precise discrimination between genuine motion reuse and merely similar camera motions.

\item To the best of our knowledge, we are the first to introduce divergence into video motion representation. By combining optical flow, vorticity, and divergence, we construct a richer representation that captures translation, rotation, and zoom motions more comprehensively.

\item We also advance camera motion plagiarism analysis beyond detection by extending it to temporal localization, enabling precise identification of reused motion segments in both the reference and query videos.

\item Beyond the methodological extensions, we further expand CineFlow, the first dedicated motion dataset, with pairwise motion samples, hard negatives, partial plagiarism pairs, and temporal annotations, forming CineFlow++.
\end{itemize}

The rest of this paper is organized as follows. Section \ref{sec:relatedworks} reviews related work relevant to this study. Section \ref{sec:method} presents the proposed method and provides the theoretical analysis. Section \ref{sec:experiments} reports the experimental results. Finally, Section \ref{sec:conclusion} concludes the paper.

\section{Related Work}
\label{sec:relatedworks}
\subsection{Camera Motion}
Camera motion is an essential component of video creation. Beyond changing the viewing perspective, it can also convey a video creator’s distinctive narrative style \cite{GenDoP} \cite{AKiRa}. For example, dolly zooms can be used to evoke tension \cite{liang2020vertigo}, while FPV drone shots can create a dynamic and immersive viewing experience \cite{6dof}. Such camera movements often require specialized equipment and careful coordination during filming. Therefore, camera motion should be regarded as a high-value form of artistic expression.

With the rapid progress of video generation models \cite{TMMvideo} \cite{bu2025bytheway} \cite{yuan2025identity} \cite{Grid}, increasing attention has been devoted to camera motion as a key factor in producing cinematic videos. Beyond generating high-quality visual content, these models are expected to support fine-grained camera motion. Early video generation models relied on prompts such as “pan left” or “zoom in”, but such descriptions provide only coarse guidance and cannot capture complex camera trajectories. Recent studies have addressed this limitation by incorporating camera motion into the generating process. MotionCtrl (\textit{Tencent})\cite{wang2024motionctrl} and CameraCtrl (\textit{ByteDance})\cite{he2025cameractrl} enable video diffusion models to follow explicit camera trajectories, while CameraCtrl II (\textit{ByteDance})\cite{cameractrl2} extends this capability to larger camera movements and iterative trajectory adjustment. ReCamMaster (\textit{Kuaishou})\cite{ReCamMaster} further supports video generation under flexible camera trajectory control. CameraBench (\textit{Adobe})\cite{fang2025camerabench} complements these advances with a systematic benchmark for camera-motion understanding.

These advances enable increasingly flexible camera control, but also lower the barrier to acquiring high-value camera motion. With only a simple prompt or a reference trajectory, users can reproduce these motions at minimal cost. Consequently, protecting high-value camera motion from unauthorized imitation has emerged as a new challenge in multimedia forensics.

\subsection{Generative Video Forensics}
Generative video forensics aims to identify synthetic or manipulated videos and protect the ownership of video content. Existing approaches can be broadly divided into passive detection and proactive defense. Passive forensic methods detect intrinsic traces left by video manipulation or generation. Recent methods have explored various forensic cues: some identify spatiotemporal inconsistencies in video content \cite{TMM2}, while others leverage weakly supervised spatiotemporal learning for frame-level forgery localization \cite{CoDL} or 3D facial representations to reveal inherent forgery artifacts \cite{3DMM}. Beyond these approaches, efforts have also been made to improve detection robustness against noisy-label attacks \cite{TMM3}.

Proactive methods protect video ownership by embedding imperceptible watermarks before distribution or during generation. Early video watermarking methods \cite{tifs-wmvideo2} \cite{tifs-wmvideo1} \cite{tip2} primarily focused on imperceptibility and robustness to common video distortions. Recent methods have further explored efficient watermarking tailored to generative models. Video Seal \cite{fernandez2024video} introduces an open and efficient framework for video watermark embedding and detection. Dual Defense \cite{DualDefense} employs robust adversarial watermarking to jointly achieve copyright traceability and protection against face-swapping. VideoShield \cite{VIDEOSHIELD} incorporates watermarking into diffusion-based video generation, whereas Video Signature \cite{videosignature} and LVMark \cite{lvmark} specifically focus on latent video diffusion models. Safe-Sora \cite{SafeSora} introduces graphical watermarking directly into text-to-video generation, while SIGMark \cite{SIGMark} enables scalable in-generation watermarking with blind extraction. SPDMark \cite{SPDMark} further explores selective parameter displacement to achieve robust watermark embedding in video diffusion models.

However, both passive detection and proactive defense methods primarily target visual content. In contrast, camera motion constitutes a higher-level dynamic property that may remain highly similar even when the visual appearance changes substantially. Consequently, these methods are ill-suited to detecting camera motion plagiarism. Recently, Zhang et al. \cite{cineguard} introduced CineGuard for camera motion plagiarism detection. Despite pioneering camera motion protection as a new forensic task, three limitations remain: an ambiguous plagiarism criterion, limited motion representation, and insufficient temporal localization.

\begin{figure*}[t]
\centering
\includegraphics[width=\textwidth]{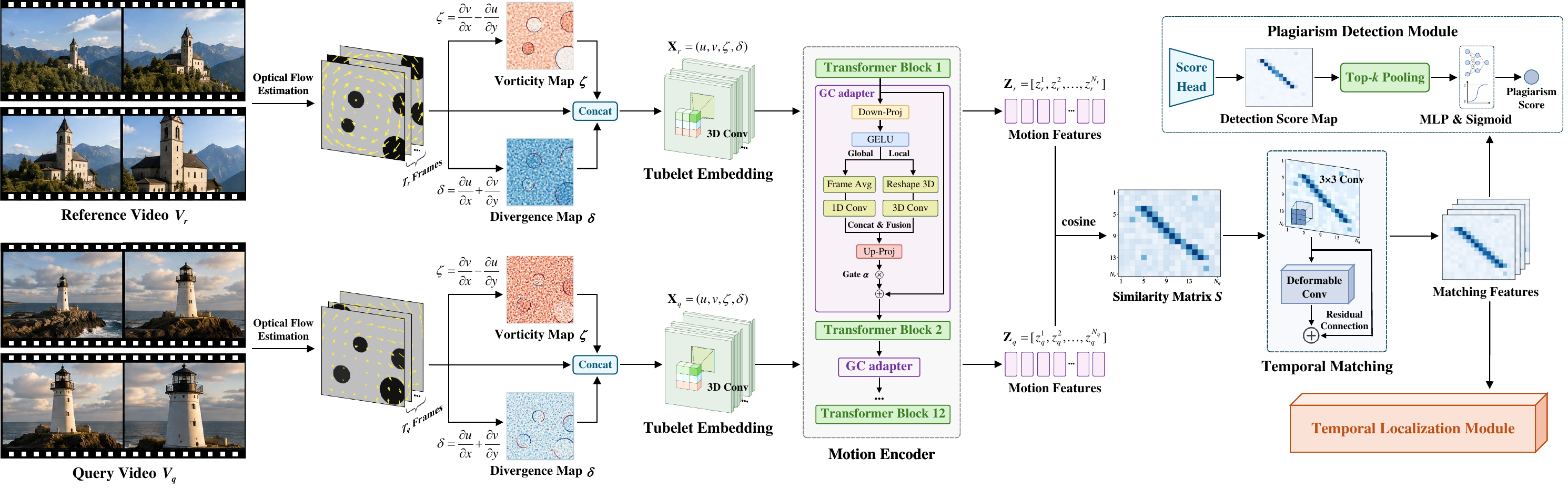}
\caption{Overview of the proposed camera motion plagiarism detection and localization framework. Given a reference video and a query video, we construct divergence-augmented motion representations and extract segment-level motion features. Cross-video motion matching is then performed to produce matching features, which are used for both plagiarism detection and temporal localization.}
\label{pipeline}
\end{figure*}

\begin{figure*}[t]
\centering
\includegraphics[width=\textwidth]{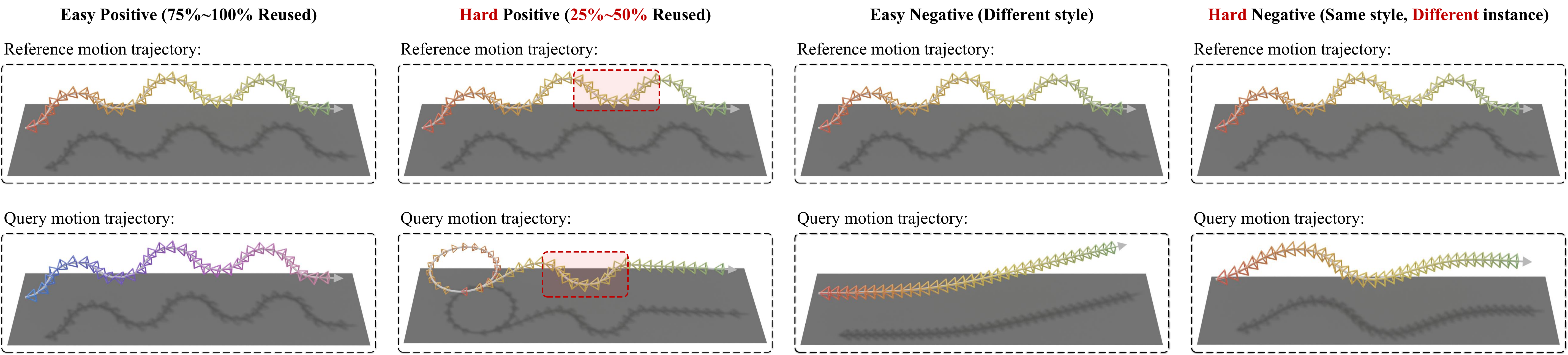}
\caption{Illustration of the four types of training pairs in CineFlow++. Easy positive pairs share a large proportion (75\%–100\%) of the same motion instance, whereas hard positive pairs share only a shorter segment (25\%–50\%). Easy negative pairs are sampled from different camera motion styles, while hard negative pairs share the same motion style but originate from distinct motion instances.}
\label{motion}
\end{figure*}

\section{Methodology}
\label{sec:method}
In this section, we first introduce the problem formulation and the construction of CineFlow++, an extension of CineFlow for pairwise plagiarism analysis with samples of varying difficulty. We then describe the divergence-augmented motion representation and the proposed method for plagiarism detection and temporal localization.

\subsection{Problem Formulation}
\textbf{Task Input.} Given a reference video $V_{r}=\{I^{t}_{r}\}_{t=1}^{T_r}$ and a query video $V_{q}=\{I^{t}_{q}\}_{t=1}^{T_q}$, our goal is to determine whether the query video reuses the camera motion from the reference video. Here, $I^{t}_{r}$ and $I^{t}_{q}$ denote the $t$-th frames, and $T_r$ and $T_q$ denote the corresponding numbers of frames. The two videos may differ substantially in content and appearance. We therefore compare the camera motion of continuous temporal segments rather than their visual content.

\textbf{Task Objectives.} Specifically, the task consists of two objectives: plagiarism detection and plagiarism localization. The former detects whether the query video contains camera motion plagiarized from the reference video, while the latter identifies the temporal regions in which the plagiarism occurs. This enables our method to handle partial plagiarism, which was not supported by our previous conference version.

\textbf{Plagiarism Criterion.} We first establish a criterion for plagiarism detection. Motion in a $V_{q}$ is considered plagiarized if it satisfies the following conditions with respect to the $V_{r}$. First, the segments exhibit similar compositions of basic camera movements, such as translation, rotation, and zoom, with comparable temporal ordering. Second, they exhibit similar motion directions, speeds, and trajectory shapes. Finally, these similarities persist over a continuous temporal interval rather than occurring only in isolated frames. Thus, sharing a general camera motion style alone does not constitute plagiarism.

\textbf{Task Outputs.} Given $V_r$ and $V_q$, the model outputs a plagiarism probability $P\in[0,1]$. A video pair is classified as plagiarized when $P$ exceeds a decision threshold $\tau$. When plagiarism is detected, the model further predicts the corresponding temporal intervals $\mathcal{I}_{r}$ and $\mathcal{I}_{q}$ in $V_r$ and $V_q$, respectively. These intervals locate the corresponding plagiarized motion segments in the two videos.

\begin{table}[t]
\centering
\small
\caption{characteristics of different training pair difficulty levels.}
\label{tab:pair_difficulty}
\setlength{\tabcolsep}{1mm}
\renewcommand{\arraystretch}{1.2}

\resizebox{\columnwidth}{!}{%
\begin{tabular}{lcccc}
\toprule
Sample Type &
Motion Style &
Motion Instance &
Reused Ratio &
Label \\
\midrule
Easy Positive & Same & Same & 75\%--100\% & 1 \\
Hard Positive & Same & Same & 25\%--50\% & 1 \\
Easy Negative & Different & Different & 0\% & 0 \\
Hard Negative & Same & Different & 0\% & 0 \\
\bottomrule
\end{tabular}
}
\end{table}

\subsection{CineFlow++: Fine-grained Extension of CineFlow}
\textbf{Motivation.} The original CineFlow dataset focuses on camera motion styles but lacks fine-grained distinctions among motion instances, limiting its ability to distinguish true motion plagiarism from mere style similarity. The original CineFlow also does not support partial plagiarism detection or localization. We therefore introduce CineFlow++, a fine-grained extension of CineFlow that constructs labeled video pairs for plagiarism detection and temporal localization.

Specifically, we construct positive and negative pairs with varying difficulty levels. Positive pairs share a continuous segment from the same motion instance across the reference and query videos, while non-matching segments are placed before or after the shared segment to simulate partial plagiarism. Based on the proportion of shared motion, positive pairs are divided into easy positives and hard positives. In contrast, negative pairs contain no shared motion. Easy negatives are sampled from different motion styles, whereas hard negatives share the same motion style but originate from distinct motion instances. The characteristics of these four sample types are summarized in Table~\ref{tab:pair_difficulty}. Fig.~\ref{motion} further illustrates the corresponding camera motion trajectory relationships between reference and query clips for the four sample types.

During pair construction, the temporal boundaries of the shared motion segments are automatically tracked, enabling precise localization labels without manual annotation. For each positive pair, we record the ground-truth intervals 
$\mathcal{I}_r^{\mathrm{gt}}$ and $\mathcal{I}_q^{\mathrm{gt}}$ 
in the reference and query sequences, respectively, and convert them into binary temporal masks $m_r$ and $m_q$, where 1 indicates plagiarized positions and 0 otherwise. Negative pairs use all-zero masks. These masks serve as localization labels during training.

\subsection{Divergence-augmented Motion Representation}
\textbf{Motivation.} The previous CineGuard represents camera motion using optical flow $(u,v)$ and further introduces vorticity $\zeta$ to
characterize rotational camera motion. However, these cues are less effective for zoom-related motion, which typically appears as radial expansion or contraction with weak rotational responses. To address this
limitation, we further introduce flow divergence to better characterize such patterns.

As shown in Fig. \ref{pipeline}, given a video, we first extract its optical flow between consecutive frames. Each flow field is represented as $\mathbf{F}=(u,v)$, where $u$ and $v$ denote the horizontal and vertical motion components, respectively. The divergence of $\mathbf{F}$ is computed as
\begin{equation}
\delta =
\frac{\partial u}{\partial x}
+
\frac{\partial v}{\partial y}
\end{equation}
where $x$ and $y$ denote the horizontal and vertical spatial
coordinates, respectively.

The divergence $\delta$ characterizes the expansion or contraction of the optical-flow field. A positive divergence generally corresponds to the expanding flow pattern induced by zoom-in, whereas a negative divergence corresponds to the contracting pattern induced by zoom-out.

To analyze the spatial dependence of optical flow under zoom motion, we consider an ideal zoom centered at $(c_x,c_y)$. Let $\kappa$ denote the scaling factor between two consecutive frames. For a pixel at $(x,y)$ in the first frame, its position $(x',y')$ after zooming satisfies
\begin{equation}
x'-c_x=\kappa(x-c_x), \quad
y'-c_y=\kappa(y-c_y)
\end{equation}
Since optical flow measures the displacement between consecutive frames, its horizontal and vertical components are
\begin{equation}
\begin{aligned}
u &= x'-x = (\kappa-1)(x-c_x)\\
v &= y'-y = (\kappa-1)(y-c_y)
\end{aligned}
\end{equation}
Therefore, both components depend explicitly on the spatial coordinates $(x,y)$. The corresponding flow magnitude is:
\begin{equation}
\|\mathbf{F}(x,y)\|
=
|\kappa-1|
\sqrt{(x-c_x)^2+(y-c_y)^2}
\end{equation}
which increases with the distance from the zoom center. Hence, even for the same zoom factor, raw optical flow produces spatially varying responses, making it less suitable for directly characterizing the zoom motion.

In contrast, applying the divergence operator yields
\begin{equation}
\begin{aligned}
\delta
&=
\frac{\partial u}{\partial x}
+
\frac{\partial v}{\partial y}
=
2(\kappa-1)
\end{aligned}
\end{equation}
which is independent of both the spatial coordinates $(x,y)$ and the
zoom center $(c_x,c_y)$. Thus, divergence provides a spatially invariant characterization of zoom motion.

\begin{figure}[t]
\centering
\includegraphics[width=\columnwidth]{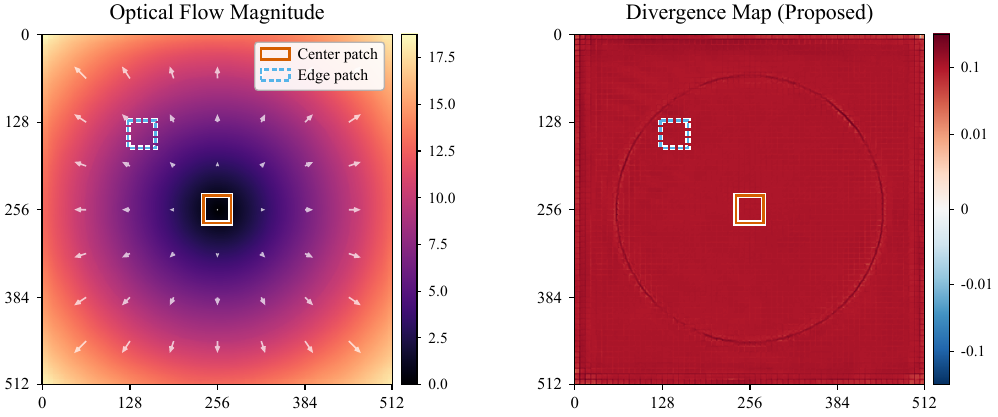}
\caption{Optical flow magnitude (left) and divergence map (right) under a zoom-in motion. The center and edge patches are highlighted for comparison.}
\label{magnitude_divergence}
\end{figure}

\begin{figure}[t]
\centering
\includegraphics[width=\columnwidth]{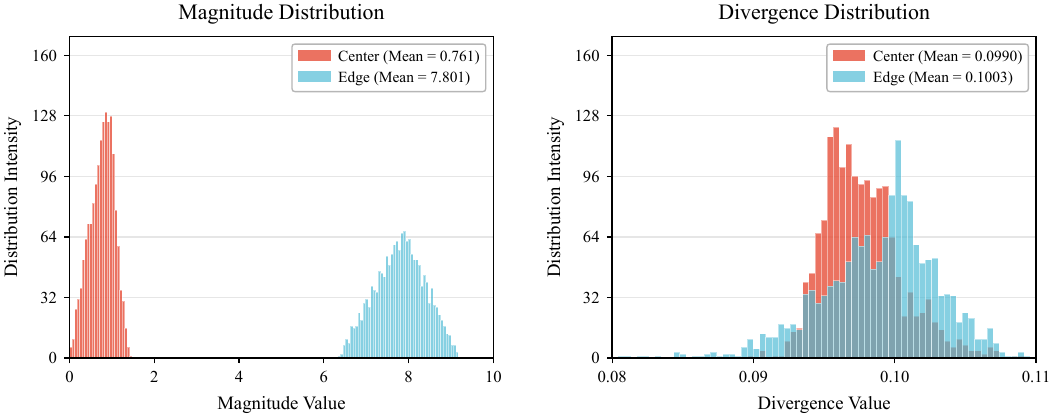}
\caption{Comparison of optical flow magnitude and divergence distributions between center and edge patches under a zoom-in motion, illustrating the spatial consistency of divergence.}
\label{patch_distributions}
\end{figure}

To illustrate this property, Fig.~\ref{magnitude_divergence} visualizes the optical flow magnitude and divergence map under a zoom-in motion. The optical flow magnitude exhibits substantial spatial variation, with larger responses near the image boundaries and smaller responses around the zoom center. In contrast, the divergence map remains relatively uniform across the image. This difference is further quantified in Fig.~\ref{patch_distributions}, which compares the distributions of the two representations in the center and edge patches. The mean optical flow magnitudes differ considerably between the two regions (0.761 vs. 7.801), whereas the corresponding divergence means are nearly identical (0.0990 vs. 0.1003). These results support the spatial consistency of divergence under zoom motion.

Finally, we concatenate the optical-flow components with vorticity and divergence to form the final representation:
\begin{equation}
\mathbf{X}=[u,v,\zeta,\delta]
\end{equation}
Here, $(u,v)$ preserve the original pixel displacement, $\zeta$ captures rotational patterns, and $\delta$ provides complementary cues for zoom-related motion. The resulting representation $\mathbf{X}$ is then fed into the motion encoder to extract motion features for subsequent detection and localization.

\begin{figure*}[t]
\centering
\includegraphics[width=\textwidth]{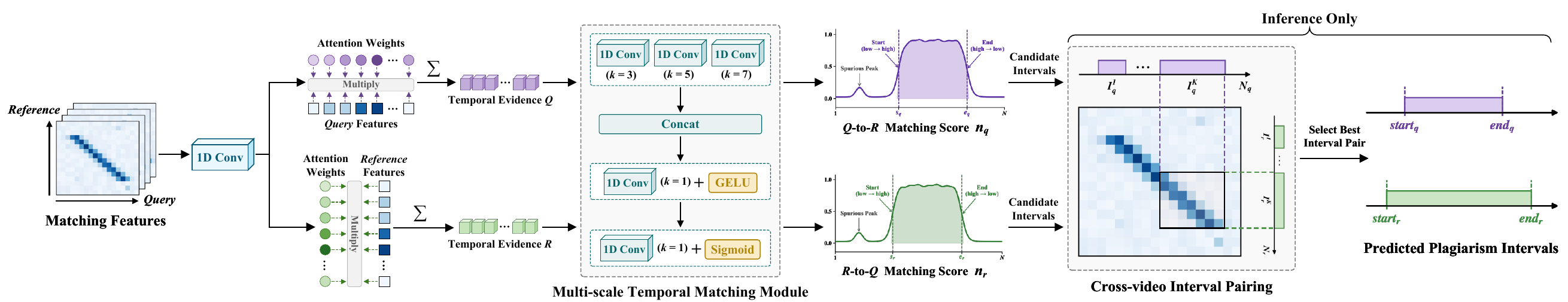}
\caption{Temporal plagiarism localization. Cross-video matching features are aggregated into query- and reference-side evidence and processed at multiple temporal scales to predict scores $n_q$ and $n_r$. At inference, high-response regions are paired by matching confidence to determine the final intervals.}
\label{localization}
\end{figure*}

\subsection{Cross-video Motion Matching}
\textbf{Motivation.} Building on the divergence-augmented representation, plagiarism detection further requires modeling temporal correspondences of camera motion across videos. A single global embedding can obscure such correspondences, especially for partial motion reuse. We therefore perform cross-video matching directly on temporal motion features.

As shown in Fig.~\ref{pipeline}, after obtaining the tubelet embeddings $\mathbf{X}_r$ and $\mathbf{X}_q$ of the two videos, we feed them into the motion encoder shared with CineGuard and retain the motion features for subsequent cross-video matching.
\begin{equation}
\mathbf{Z}_r = \{\mathbf{z}_r^i\}_{i=1}^{N_r},
\quad
\mathbf{Z}_q = \{\mathbf{z}_q^j\}_{j=1}^{N_q}
\end{equation}
where $\mathbf{z}_r^i,\mathbf{z}_q^j$ denote the motion features at temporal positions $i$ and $j$, respectively, $N_r$ and $N_q$ denote the sequence lengths.

To model the correspondence between the two videos, we compute the pairwise cosine similarity between their temporal motion features. The similarity between the $i$-th reference feature and the $j$-th query feature is defined as
\begin{equation}
S_{ij}
=
\frac{
(\mathbf{z}_r^i)^{\top}\mathbf{z}_q^j
}{
\|\mathbf{z}_r^i\|_2
\|\mathbf{z}_q^j\|_2
}
\end{equation}
By computing all feature pairs, we obtain a cross-video similarity matrix $\bm{S}$, where $S_{ij}$ measures the motion similarity between the two temporal positions $i$ in $V_r$ and $j$ in $V_q$.

However, the raw similarity matrix captures only point-wise correspondences and does not model their local continuity. Therefore, we further apply a $3\times3$ convolution to aggregate neighboring similarities, followed by a deformable convolution \cite{deformable} to adapt to temporal misalignment and variations in speed. A residual connection is then introduced to preserve the original similarity cues. The resulting matching features capture both motion similarity and local correspondence for subsequent plagiarism detection and temporal localization.

\subsection{Camera Motion Plagiarism Detection}
\textbf{Motivation.} In the previous version, plagiarism detection relied on global motion similarity, which could not reliably distinguish true motion reuse from videos that merely share a similar motion style. We therefore perform pairwise plagiarism detection based on cross-video matching features.

As shown in Fig.~\ref{pipeline}, the matching features are first mapped to a two-dimensional detection score map, where each response represents the local plagiarism evidence between the corresponding temporal regions of $V_r$ and $V_q$. Since camera motion plagiarism may occur only within a partial temporal interval, global pooling may dilute these informative responses. We therefore apply Top-$k$ pooling with $k=10\%$ to retain the highest-scoring responses, followed by an MLP and a sigmoid function to obtain the final plagiarism probability $P\in[0,1]$. A video pair is classified as plagiarized when $P$ exceeds a decision threshold $\tau$.

\subsection{Temporal Plagiarism Localization}
\textbf{Motivation.} Plagiarism detection only indicates whether camera motion reuse exists between two videos, but cannot identify where the reused motion occurs. We therefore introduce temporal localization to identify the corresponding plagiarized intervals in $V_r$ and $V_q$.

As shown in Fig. \ref{localization}, we first project the two-dimensional matching features onto the temporal dimensions of $V_r$ and $V_q$ to obtain bidirectional temporal evidence. The extracted temporal evidence is further modeled using multi-scale 1D convolutions to generate temporal matching scores. Based on these scores, candidate plagiarism intervals are generated from both videos and subsequently paired by evaluating their cross-video correspondence in the matching feature space.

Since the two-dimensional matching features jointly encode temporal positions from both videos, they cannot be directly used to determine plagiarism boundaries on either individual timeline. We therefore apply a 1D convolution to predict attention weights along the two temporal dimensions and aggregate the matching features into query-side and reference-side temporal evidence.

Since plagiarized motion segments may vary substantially in duration, a single temporal receptive field may fail to capture their diverse temporal patterns. Consequently, we further process the bidirectional temporal evidence using three parallel 1D convolutions with kernel sizes $3$, $5$, and $7$. Their outputs are concatenated and fused to capture multi-scale temporal context. The fused features are further projected by a 1D convolution with GELU, followed by another 1D convolution and a sigmoid function to produce query-side and reference-side matching scores, denoted as $n_q$ and $n_r$, respectively. These scores indicate the likelihood that each temporal position belongs to a plagiarized motion segment.

Based on the temporal matching scores, we identify continuous high-response regions in $V_q$ and $V_r$ as candidate plagiarism intervals, yielding $\{I_q^k\}_{k=1}^{K_q}$ and $\{I_r^l\}_{l=1}^{K_r}$, respectively, where $K_q$ and $K_r$ denote the numbers of candidate intervals.

However, independently localized high-response regions indicate only suspicious temporal locations and do not guarantee valid cross-video correspondence. We therefore evaluate candidate interval pairs using the original matching features. For each candidate pair, we extract the corresponding region from the matching map and aggregate its responses to measure the interval-level matching confidence.

The pair with the highest confidence is selected as the final localization result, yielding the corresponding plagiarism intervals $\hat{\mathcal{I}}_r=[\hat{s}_r,\hat{e}_r]$ and $\hat{\mathcal{I}}_q=[\hat{s}_q,\hat{e}_q]$ in the reference and query videos, respectively.

\subsection{Training Objectives}
We jointly optimize plagiarism detection and temporal localization. Given the plagiarism label $y\in\{0,1\}$ and the predicted probability $P$, the detection loss is defined as
\begin{equation}
\mathcal{L}_{\mathrm{det}}
=
-y\log P-(1-y)\log(1-P)
\end{equation}
For localization, the Q-to-R and R-to-Q matching scores, $n_q$ and $n_r$, are supervised by the corresponding ground-truth masks $m_q$ and $m_r$. To alleviate temporal class imbalance, we combine weighted binary cross-entropy and Dice loss:
\begin{equation}
\begin{aligned}
\mathcal{L}_{\mathrm{loc}}
=&\,
\mathcal{L}_{\mathrm{WBCE}}(n_q,m_q)
+
\mathcal{L}_{\mathrm{WBCE}}(n_r,m_r)
\\
&+
y\lambda_{\mathrm{dice}}
[
\mathcal{L}_{\mathrm{Dice}}(n_q,m_q)
+
\mathcal{L}_{\mathrm{Dice}}(n_r,m_r)
]
\end{aligned}
\end{equation}
The overall objective is
\begin{equation}
\mathcal{L}
=
\mathcal{L}_{\mathrm{det}}
+
\lambda_{\mathrm{loc}}
\mathcal{L}_{\mathrm{loc}}
\end{equation}
Candidate interval generation and cross-video interval pairing are applied only during inference.

\section{Experiments}
\label{sec:experiments}
\subsection{Dataset and protocol.}
We conduct experiments on the CineFlow++ dataset, which contains 10,000 camera motion instances spanning 11 camera motion styles. For each instance, we generate two clips with different scene configurations but the same camera motion, resulting in 20,000 optical-flow clips. Each clip consists of 32 consecutive flow fields with a spatial resolution of $224\times224$. These clips are further organized into a total of 55,000 video pairs for plagiarism detection and temporal localization.

To prevent data leakage, we partition camera motion instances and their associated source clips into training, validation, and test sets, ensuring no overlap across splits. Video pairs are then independently constructed within each split, yielding 40,000, 5,000, and 10,000 pairs, respectively, at a ratio of $8{:}1{:}2$. Each split contains equal numbers of easy positives, hard positives, easy negatives, and hard negatives.

Positive pairs share a continuous motion segment from the same motion instance, while additional non-matching motion segments are inserted to simulate partial plagiarism. Based on the shared-motion ratio, positive pairs are categorized as easy 75\%–100\% or hard 25\%–50\%. Temporal scaling factors ranging from $0.8$ to $1.25$ are applied to simulate motion speed variations. Negative pairs are sampled from either different motion styles or distinct instances of the same style. The start and end positions of shared segments are automatically recorded as temporal localization annotations.

All experiments are conducted on a workstation equipped with one NVIDIA H200 GPU and two Intel Xeon Platinum 8558 CPUs. We train the model for 12 epochs using the AdamW optimizer with a learning rate of $1\times10^{-4}$ and a batch size of 32. The final model checkpoint and decision threshold are selected exclusively on the validation set, while the test set is reserved for final evaluation.

\subsection{Baselines and Evaluation Metrics}
\textbf{Baselines.}
For plagiarism detection, we compare our method with the original CineGuard, general video representation methods including VideoMAE2 \cite{wang2023videomae}, ViCLIP \cite{wang2024internvideo2}, DINO v3 \cite{simeoni2025dinov3}, and VideoMamba \cite{VideoMamba}, as well as video similarity methods ViSiL \cite{ViSiL} and S$^2$VS \cite{S2VS}. For the four general video representation baselines, we freeze the publicly available pretrained backbones and train a pairwise detection head on the CineFlow++ training split using pair-level labels. This adaptation is necessary to enable pairwise plagiarism prediction from individual video representations.

For temporal localization, we adopt CineGuard-SW, DP \cite{DP}, SPD \cite{SPD}, TransVCL \cite{transvcl}, RTR \cite{RTR}, and TCR \cite{TCR} as baselines. Since the original CineGuard uses a single global representation and cannot localize partial plagiarism, we derive CineGuard-SW (Sliding Window) by applying CineGuard to overlapping temporal windows and merging consecutive high similarity window pairs into predicted intervals. DP and SPD are implemented based on the VCSL benchmark \cite{VCSL}, while TCR is adapted to the reference-query video pair localization setting. All methods are compared under the same evaluation protocol. General video representation and video similarity methods process RGB videos following their original settings, whereas CineGuard and our method first extract optical flow from input videos to construct camera motion representations.

\textbf{Evaluation metrics.}
For plagiarism detection, we report Accuracy, Precision, Recall, F1-score, AUROC, and AUPRC. For Accuracy, Precision, Recall, and F1-score, a video pair is classified as plagiarized when its predicted probability exceeds $\tau=0.475$, where the threshold is selected on the validation set. For temporal localization, we adopt segment-level Precision, Recall, and F1-score, together with mIoU to measure the temporal overlap between predicted and ground-truth intervals. Each metric is computed separately on the reference and query videos and then averaged.

\textbf{Generative video models.}
We evaluate the generalization ability of our method on videos generated by camera motion generation models, including MotionCtrl (\textit{Tencent})\cite{wang2024motionctrl}, CameraCtrl (\textit{ByteDance})\cite{he2025cameractrl}, DualCamCtrl (\textit{HKUST})\cite{zhang2025dualcamctrl}, and ReCamMaster (\textit{Kuaishou})\cite{ReCamMaster}. We further evaluate our method on commercial video generation models, including Veo \cite{veo3}, Seedance \cite{jimeng2025}, and Runway \cite{runway}.

\begin{table*}[t]
\centering
\small

\setlength{\tabcolsep}{3.8pt}
\renewcommand{\arraystretch}{1.1}

\caption{comparison of camera motion plagiarism detection methods on videos generated by different camera motion generation models.}
\label{tab:generated_detection}

\resizebox{0.94\textwidth}{!}{%
\begin{tabular}{
    l
    l
    *{7}{S[table-format=1.4]}
    >{\columncolor{blue!5}}S[table-format=1.4]
}
\toprule

Generator
& Metric
& {CineGuard \tablecite{cineguard}}
& {VideoMAE2 \tablecite{wang2023videomae}}
& {ViCLIP \tablecite{wang2024internvideo2}}
& {DINOv3 \tablecite{simeoni2025dinov3}}
& {VideoMamba \tablecite{VideoMamba}}
& {ViSiL \tablecite{ViSiL}}
& {S$^2$VS \tablecite{S2VS}}
& {\textbf{Ours}}
\\

\midrule

% ==================== MotionCtrl ====================
\multirow{6}{*}{MotionCtrl \tablecite{wang2024motionctrl}}
& Accuracy
& 0.8148 & 0.4852 & 0.4897 & 0.5992 & 0.4497 & 0.3982 & 0.3930
& \bfseries 0.9268 \\

& Precision
& 0.8105 & 0.5031 & 0.5066 & 0.6230 & 0.4775 & 0.4507 & 0.4472
& \bfseries 0.8908 \\

& Recall
& 0.8393 & 0.6212 & 0.6288 & 0.5758 & 0.6439 & 0.7311 & 0.7204
& \bfseries 0.9789 \\

& F1-score
& 0.8246 & 0.5559 & 0.5611 & 0.5985 & 0.5483 & 0.5576 & 0.5518
& \bfseries 0.9328 \\

& AUROC
& 0.7857 & 0.6526 & 0.6317 & 0.7194 & 0.5455 & 0.5117 & 0.5137
& \bfseries 0.8946 \\

& AUPRC
& 0.8309 & 0.6858 & 0.6193 & 0.6971 & 0.5395 & 0.4808 & 0.5039
& \bfseries 0.9613 \\

\midrule

% ==================== CameraCtrl ====================
\multirow{6}{*}{CameraCtrl \tablecite{he2025cameractrl}}
& Accuracy
& 0.7954 & 0.4076 & 0.4495 & 0.4636 & 0.4193 & 0.4366 & 0.4482
& \bfseries 0.8995 \\

& Precision
& 0.7173 & 0.4065 & 0.4198 & 0.4303 & 0.4064 & 0.4127 & 0.4232
& \bfseries 0.8325 \\

& Recall
& 0.8208 & \bfseries 0.9909 & 0.9232 & 0.9818 & 0.9273 & 0.9091 & 0.9806
& 0.9427 \\

& F1-score
& 0.7656 & 0.5765 & 0.5772 & 0.5983 & 0.5651 & 0.5677 & 0.5912
& \bfseries 0.8842 \\

& AUROC
& 0.7611 & 0.4969 & 0.5326 & 0.5707 & 0.5062 & 0.4213 & 0.5306
& \bfseries 0.8911 \\

& AUPRC
& 0.7635 & 0.4146 & 0.4799 & 0.4419 & 0.4905 & 0.3438 & 0.4505
& \bfseries 0.8855 \\

\midrule

% ==================== DualCamCtrl ====================
\multirow{6}{*}{DualCamCtrl \tablecite{zhang2025dualcamctrl}}
& Accuracy
& 0.8362 & 0.8131 & 0.7785 & 0.7947 & 0.7787 & 0.7961 & 0.7703
& \bfseries 0.9429 \\

& Precision
& 0.8052 & 0.7288 & 0.7049 & 0.7104 & 0.6965 & 0.7209 & 0.7031
& \bfseries 0.9034 \\

& Recall
& 0.8477 & 0.9430 & 0.8885 & 0.9318 & 0.9162 & 0.9056 & 0.8634
& \bfseries 0.9802 \\

& F1-score
& 0.8259 & 0.8222 & 0.7861 & 0.8062 & 0.7914 & 0.8028 & 0.7750
& \bfseries 0.9402 \\

& AUROC
& 0.8182 & 0.6067 & 0.5556 & 0.6733 & 0.3267 & 0.4033 & 0.6156
& \bfseries 0.9256 \\

& AUPRC
& 0.8129 & 0.7657 & 0.7311 & 0.8634 & 0.5943 & 0.6473 & 0.7646
& \bfseries 0.9302 \\

\midrule

% ==================== ReCamMaster ====================
\multirow{6}{*}{ReCamMaster \tablecite{ReCamMaster}}
& Accuracy
& 0.8333 & 0.7622 & 0.6994 & 0.7870 & 0.6495 & 0.7210 & 0.7592
& \bfseries 0.9681 \\

& Precision
& 0.8404 & 0.7097 & 0.6721 & 0.7500 & 0.6491 & 0.6923 & 0.7258
& \bfseries 0.9544 \\

& Recall
& 0.8692 & 0.9778 & 0.9105 & 0.9329 & 0.8223 & 0.9085 & 0.9201
& \bfseries 0.9907 \\

& F1-score
& 0.8546 & 0.8224 & 0.7733 & 0.8315 & 0.7255 & 0.7858 & 0.8115
& \bfseries 0.9722 \\

& AUROC
& 0.8487 & 0.5956 & 0.4089 & 0.6807 & 0.7444 & 0.3789 & 0.7889
& \bfseries 0.9680 \\

& AUPRC
& 0.8319 & 0.7695 & 0.6445 & 0.7930 & 0.9041 & 0.5973 & 0.8869
& \bfseries 0.9533 \\

\bottomrule
\end{tabular}%
}
\end{table*}

\begin{table}[t]
\centering
\small
\caption{comparison of camera motion plagiarism detection methods on cineflow++. the best results are highlighted in bold.}
\label{tab:cineflow_detection}
\setlength{\tabcolsep}{0.5mm}
\def\arraystretch{1.2}
\resizebox{\columnwidth}{!}{%
\begin{tabular}{
    l
    *{6}{S[table-format=1.4]}
}
\toprule

Method
& {Accuracy$\uparrow$}
& {Precision$\uparrow$}
& {Recall$\uparrow$}
& {F1-score$\uparrow$}
& {AUROC$\uparrow$}
& {AUPRC$\uparrow$}
\\

\midrule

ViSiL \tablecite{ViSiL}
& 0.5005
& 0.5003
& 0.9594
& 0.6577
& 0.4997
& 0.4264
\\

S$^2$VS \tablecite{S2VS}
& 0.4973
& 0.4986
& \bfseries 0.9722
& 0.6592
& 0.3921
& 0.4219
\\

DINOv3 \tablecite{simeoni2025dinov3}
& 0.6134
& 0.5662
& 0.9698
& 0.7150
& 0.6249
& 0.5961
\\

ViCLIP \tablecite{wang2024internvideo2}
& 0.5155
& 0.5084
& 0.9382
& 0.6595
& 0.6210
& 0.6743
\\

VideoMAE2 \tablecite{wang2023videomae}
& 0.7917
& 0.7208
& 0.9522
& 0.8205
& 0.8372
& 0.7990
\\

VideoMamba \tablecite{VideoMamba}
& 0.7002
& 0.6373
& 0.9290
& 0.7560
& 0.7896
& 0.7547
\\

CineGuard \tablecite{cineguard}
& 0.8434
& 0.8281
& 0.8667
& 0.8469
& 0.8675
& 0.8590
\\

\midrule

\rowcolor{blue!5}
\textbf{Ours}
& \bfseries 0.9508
& \bfseries 0.9327
& 0.9717
& \bfseries 0.9518
& \bfseries 0.9865
& \bfseries 0.9896
\\

\bottomrule
\end{tabular}%
}
\end{table}

\begin{table}[t]
\centering
\small
\caption{comparison of temporal plagiarism localization methods on cineflow++. the best results are highlighted in bold.}
\label{tab:cineflow_localization}
\setlength{\tabcolsep}{1.5mm}
\renewcommand{\arraystretch}{1.2}

\resizebox{\columnwidth}{!}{%
\begin{tabular}{
    l
    *{4}{S[table-format=1.4]}
}
\toprule

Method
& {Seg-Precision$\uparrow$}
& {Seg-Recall$\uparrow$}
& {Seg-F1 score$\uparrow$}
& {mIoU$\uparrow$}
\\

\midrule

DP \tablecite{DP}
& 0.3989 & 0.5546 & 0.4640 & 0.6022 \\

SPD \tablecite{SPD}
& 0.4679 & 0.4514 & 0.4595 & 0.6136 \\

RTR \tablecite{RTR}
& 0.3633 & 0.5706 & 0.4439 & 0.5328 \\

TCR \tablecite{TCR}
& 0.5714 & 0.4424 & 0.4987 & 0.4851 \\

TransVCL \tablecite{transvcl}
& 0.3831 & 0.5606 & 0.4551 & 0.5967 \\

CineGuard-SW
& 0.7027 & 0.7531 & 0.7270 & 0.7380 \\

\midrule

\rowcolor{blue!5}
\textbf{Ours}
& \bfseries 0.8636
& \bfseries 0.9488
& \bfseries 0.9042
& \bfseries 0.9257
\\

\bottomrule
\end{tabular}%
}
\end{table}

\begin{figure*}[t]
\centering
\includegraphics[width=\textwidth]{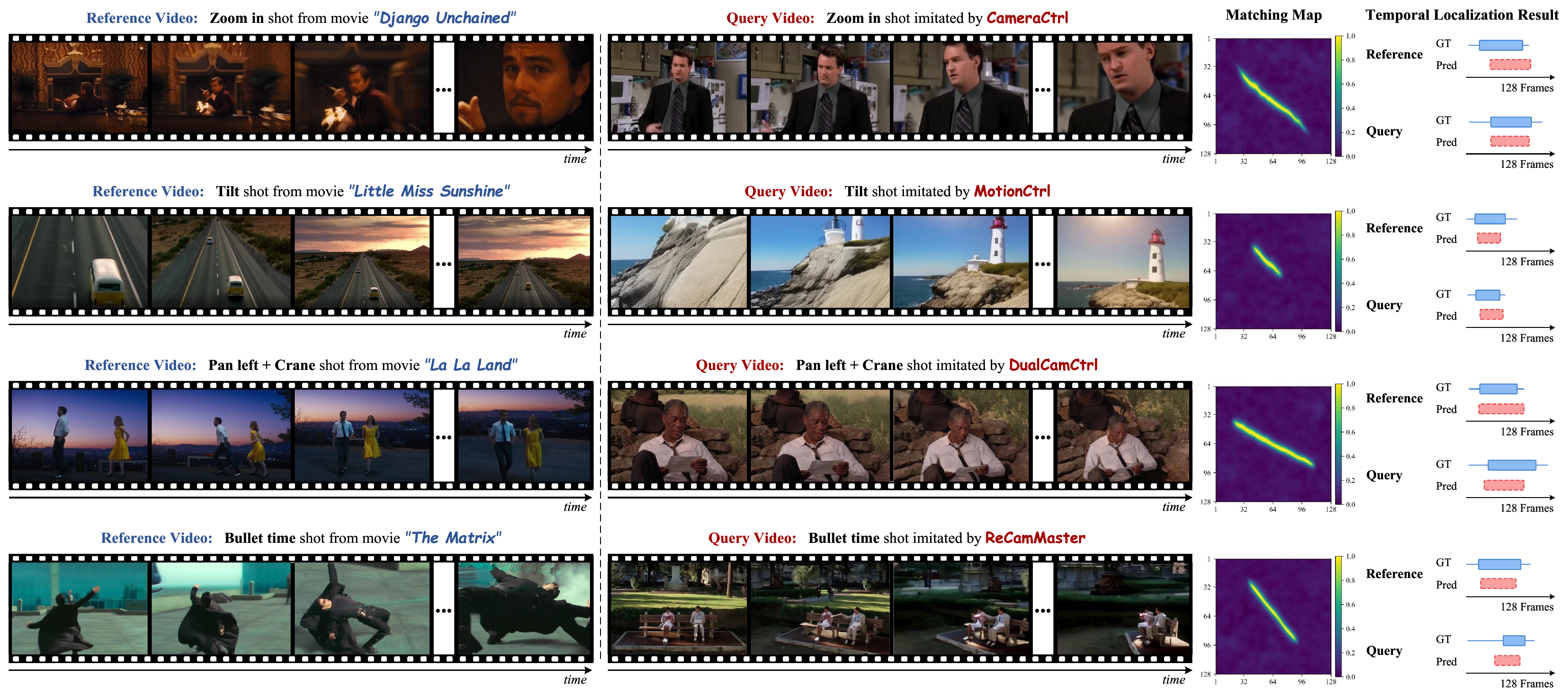}
\caption{Qualitative results of camera motion plagiarism detection and temporal localization across four camera motion generation models. Each row shows a reference video, its generated imitation, the cross-video motion matching map, and the temporal localization results. Ground-truth (GT) and predicted (Pred) intervals are shown for both videos, demonstrating accurate motion correspondence and temporal boundary localization despite changes in visual content.}
\label{visual_results_open}
\end{figure*}

\subsection{Evaluation on CineFlow++}
We evaluate plagiarism detection and temporal localization on the CineFlow++ test set, comprising 10,000 balanced video pairs across easy and hard cases. Given two test videos, plagiarism detection predicts a pair-level plagiarism score, while temporal localization further identifies the corresponding intervals in both videos. All methods follow the same evaluation protocol, with thresholds selected on the validation set.
\subsubsection{Plagiarism Detection}
As shown in Table~\ref{tab:cineflow_detection}, our method achieves the strongest overall performance while maintaining a favorable balance between Precision and Recall. Although ViSiL and S$^2$VS are representative video similarity detection methods, their performance degrades largely on motion plagiarism detection. Their high Recall but low Precision and near-random Accuracy indicate they tend to overpredict plagiarism and struggle to distinguish similar motion styles from actual reuse. These results highlight the limitations of general video similarity representations in identifying camera motion reuse when visual content changes substantially.

General video representation backbones also remain limited in this task, as their pretrained features emphasize broad visual and temporal semantics rather than subtle differences in camera motion. Their stronger performance than ViSiL and S$^2$VS is largely attributable to the pairwise detection heads trained on CineFlow++ with plagiarism labels, which provide task-specific supervision. Nevertheless, these models do not explicitly capture differential motion cues or fine-grained temporal correspondences across videos. By contrast, our method combines optical flow, vorticity, and divergence with cross-video temporal matching, enabling more reliable discrimination between actual camera motion plagiarism from mere motion-style similarity.

\subsubsection{Temporal Localization}
As shown in Table~\ref{tab:cineflow_localization}, conventional video copy localization methods perform poorly when visual content changes substantially, since their temporal alignment largely relies on visual correspondences. TCR achieves relatively high Precision but low Recall and mIoU, indicating conservative predictions that miss substantial portions of the reused motion. CineGuard-SW performs considerably better, confirming the effectiveness of camera motion representations. However, its fixed sliding windows may split plagiarized segments and fail to capture continuous temporal correspondences between the two videos.

By contrast, our method projects the motion matching features onto both temporal axes to obtain query- and reference-side evidence, and employs multi-scale convolutions to capture plagiarized segments of varying durations. Temporal-mask supervision further aligns the predicted scores with the ground-truth plagiarized regions, leading to more accurate temporal boundaries. Consequently, our method achieves the best performance across all localization metrics.

\begin{figure}[t]
\centering
\includegraphics[width=\columnwidth]{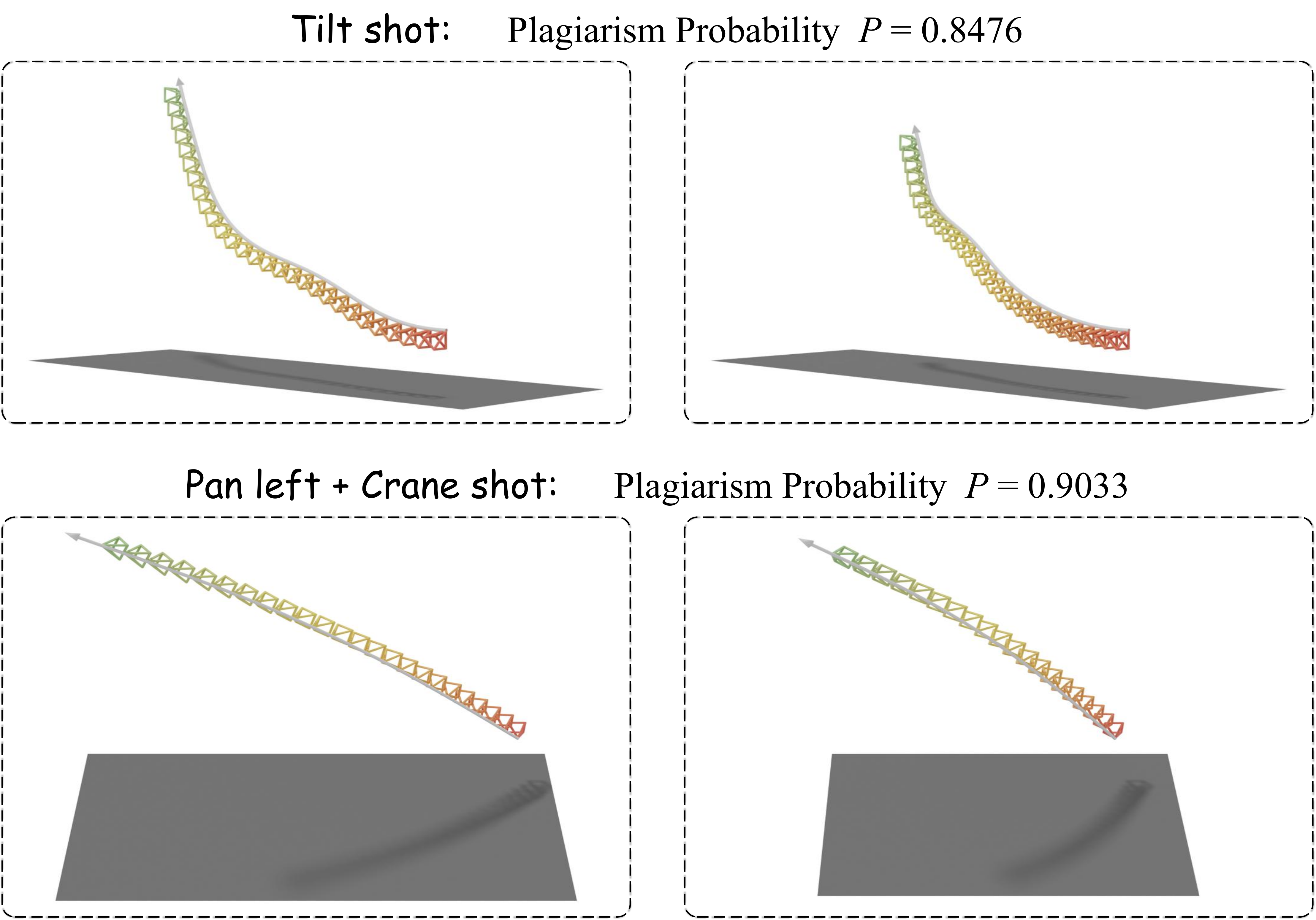}
\caption{Visualization of camera trajectories estimated from two representative reference-query pairs, along with their predicted plagiarism probabilities.}
\label{trajectory_vis}
\end{figure}

\subsection{Evaluation on Camera Motion Generation Models}
In current video generation systems, camera motion is often controlled by dedicated camera motion generation models. We therefore evaluate our method on four representative open-source models, providing a realistic setting to assess plagiarism detection and temporal localization beyond CineFlow++.

\subsubsection{Plagiarism Detection}

As shown in Table~\ref{tab:generated_detection}, our method achieves consistently strong performance across all four camera motion generation models despite their diverse motion characteristics. Compared with CineFlow++, these models introduce additional motion deviations and visual artifacts, making plagiarism detection more challenging. The stable results demonstrate that our method generalizes well beyond the motion distribution of CineFlow++.

CameraCtrl is the most challenging case, which may be partly attributed to its relatively lower video quality. Such artifacts can degrade optical-flow estimation and make temporal motion correspondences harder to establish. Several general video baselines also show very high Recall but low Precision on CameraCtrl and MotionCtrl, suggesting a tendency to overpredict plagiarism under ambiguous motion patterns. In contrast, our method achieves a more balanced detection performance across different generators.

CineGuard remains more stable than most general video representation and similarity methods, highlighting the advantage of explicit camera-motion modeling. Our method further improves upon CineGuard across all four generators, suggesting that the enriched motion representation and cross-video temporal matching provide more discriminative cues for detecting motion plagiarism. The qualitative examples in Fig.~\ref{visual_results_open} show clear and continuous cross-video matching responses despite substantial differences in scene content, providing reliable evidence for motion plagiarism detection. To further illustrate motion correspondence, Fig. \ref{trajectory_vis} visualizes the camera trajectories estimated from two representative reference-query pairs, together with their motion similarity scores. Despite differences in scene content, the videos in each pair exhibit similar camera motion patterns, providing further evidence of motion reuse across different video generation models.

\subsubsection{Temporal Localization}

\begin{table}[t]
\centering
\small
\caption{comparison of temporal plagiarism localization methods across four camera motion generation models.}
\label{tab:generated_localization}
\setlength{\tabcolsep}{0.9mm}
\renewcommand{\arraystretch}{1.2}

\resizebox{\columnwidth}{!}{%
\begin{tabular}{
    ll
    *{4}{S[table-format=1.4]}
    >{\columncolor{blue!5}}S[table-format=1.4]
}
\toprule

Generator
& Metric
& {DP \tablecite{DP}}
& {SPD \tablecite{SPD}}
& {TransVCL \tablecite{transvcl}}
& {RTR \tablecite{RTR}}
& {\textbf{Ours}}
\\

\midrule

\multirow{4}{*}{MotionCtrl}
& Seg-P
& 0.3527 & 0.3153 & 0.3941 & 0.3610 & \bfseries 0.8136 \\

& Seg-R
& 0.5702 & 0.5250 & 0.5339 & 0.5650 & \bfseries 0.8720 \\

& Seg-F1
& 0.4358 & 0.3940 & 0.4535 & 0.4405 & \bfseries 0.8418 \\

& mIoU
& 0.4228 & 0.3837 & 0.3900 & 0.4017 & \bfseries 0.8274 \\

\midrule

\multirow{4}{*}{CameraCtrl}
& Seg-P
& 0.2915 & 0.2767 & 0.3506 & 0.3485 & \bfseries 0.8154 \\

& Seg-R
& 0.5833 & 0.5871 & 0.5492 & 0.5356 & \bfseries 0.8850 \\

& Seg-F1
& 0.3887 & 0.3761 & 0.4280 & 0.4223 & \bfseries 0.8488 \\

& mIoU
& 0.4304 & 0.4186 & 0.3950 & 0.3554 & \bfseries 0.8214 \\

\midrule

\multirow{4}{*}{DualCamCtrl}
& Seg-P
& 0.2861 & 0.2950 & 0.3711 & 0.3548 & \bfseries 0.8403 \\

& Seg-R
& 0.5651 & 0.5904 & 0.6219 & 0.5500 & \bfseries 0.9101 \\

& Seg-F1
& 0.3798 & 0.3934 & 0.4648 & 0.4314 & \bfseries 0.8738 \\

& mIoU
& 0.4166 & 0.4347 & 0.4720 & 0.3517 & \bfseries 0.8952 \\

\midrule

\multirow{4}{*}{ReCamMaster}
& Seg-P
& 0.3048 & 0.3041 & 0.3703 & 0.3671 & \bfseries 0.8502 \\

& Seg-R
& 0.6050 & 0.5916 & 0.5850 & 0.5798 & \bfseries 0.9015 \\

& Seg-F1
& 0.4054 & 0.4017 & 0.4535 & 0.4496 & \bfseries 0.8751 \\

& mIoU
& 0.4481 & 0.4353 & 0.4338 & 0.3988 & \bfseries 0.9194 \\

\bottomrule
\end{tabular}%
}
\end{table}

As shown in Table~\ref{tab:generated_localization}, our method substantially outperforms existing video copy localization methods across all four generators. Conventional baselines generally achieve moderate Recall but much lower Precision, indicating that they can identify relevant temporal regions but often introduce inaccurate or redundant segments. This is mainly because similar camera motions can appear under markedly different visual content, weakening the visual correspondences on which these methods rely.

Among the baselines, TransVCL consistently achieves the highest Seg-F1, while DP achieves the highest mIoU on three generators and TransVCL performs best on DualCamCtrl. However, a large performance gap remains compared with our method. By explicitly modeling temporal correspondences across videos, our method achieves steadily high Seg-F1 and mIoU across different generators, demonstrating accurate segment localization and boundary estimation. The predicted intervals in Fig.~\ref{visual_results_open} closely align with the ground-truth regions in both videos, further demonstrating accurate temporal localization and boundary estimation.

\begin{figure}[t]
\centering
\includegraphics[width=\columnwidth]{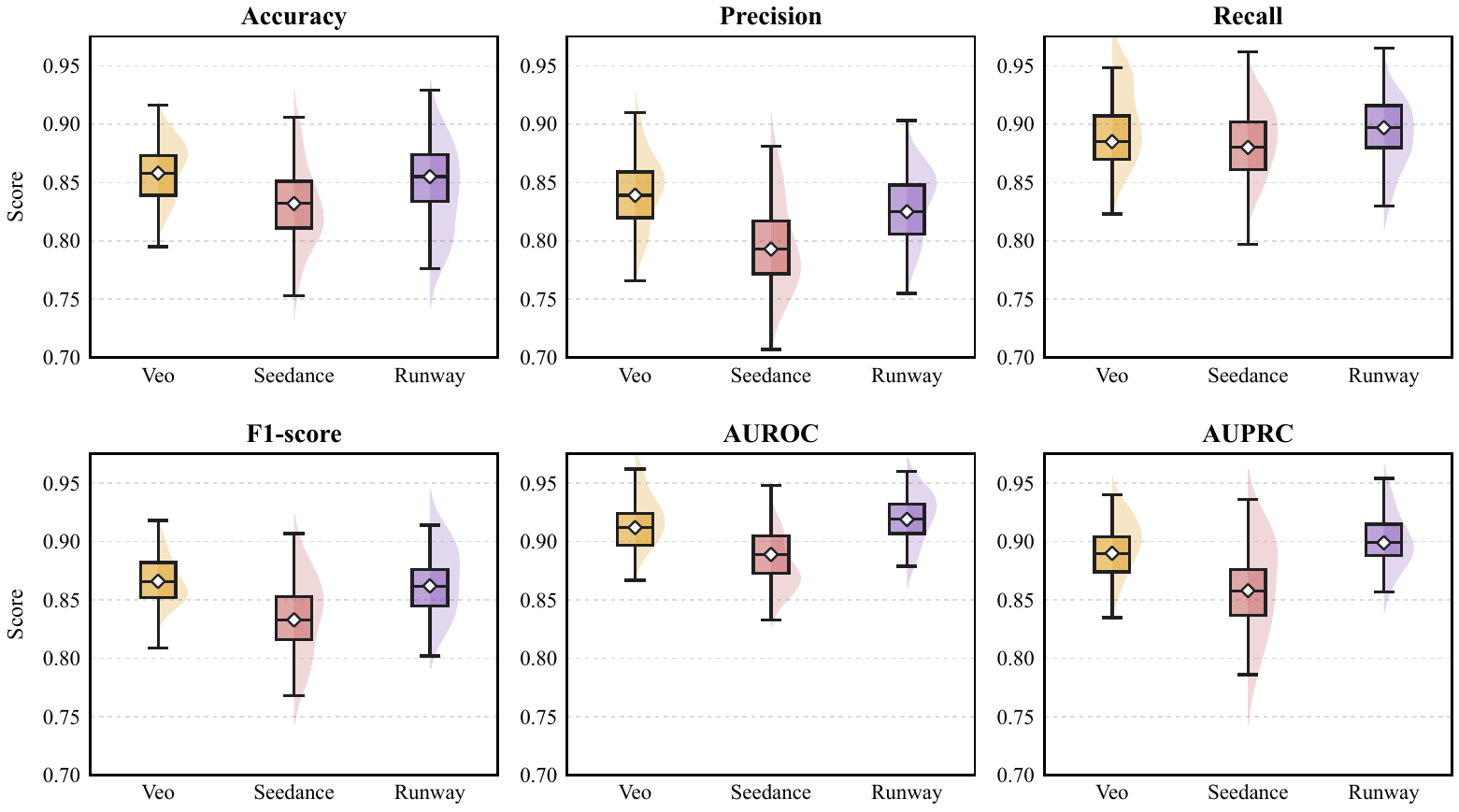}
\caption{Camera motion plagiarism detection performance across three commercial video generation models. Violin plots show score distributions, box plots summarize statistical variations, and diamonds indicate mean values.}
\label{commercial_detection}
\end{figure}

\begin{figure*}[t]
\centering
\includegraphics[width=\textwidth]{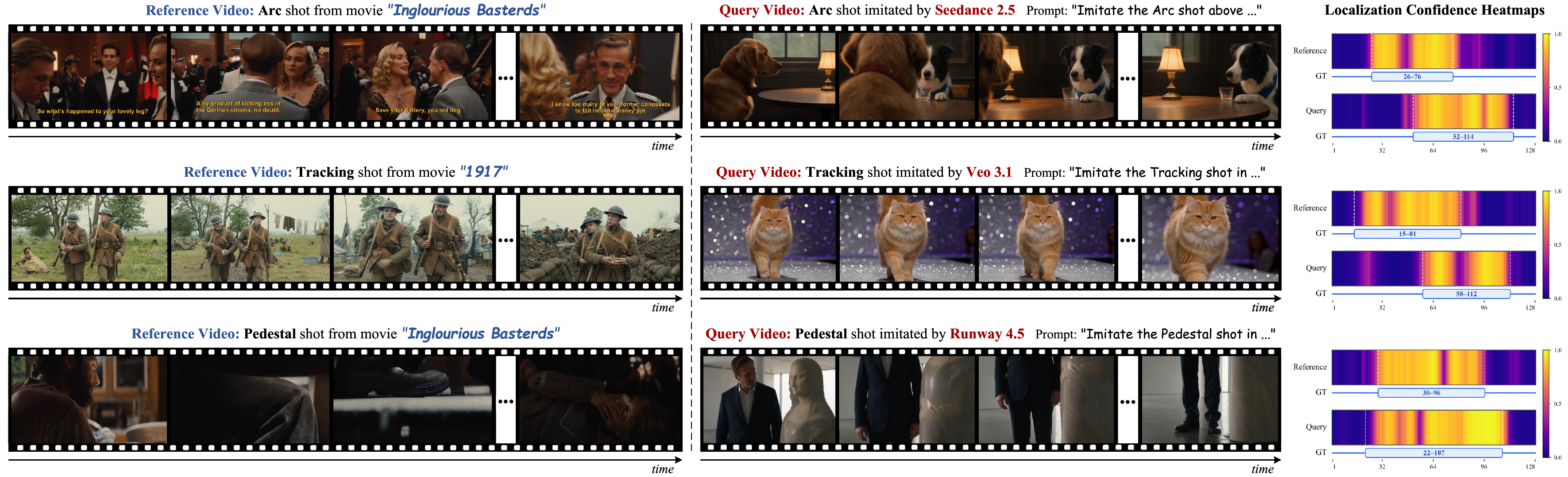}
\caption{Qualitative results of camera motion plagiarism detection and temporal localization on commercial video generation models, including Seedance 2.5, Veo 3.1, and Runway 4.5. Localization confidence heatmaps and ground-truth (GT) intervals are shown on the right.}
\label{visual_results_close}
\end{figure*}

\subsection{Evaluation on Commercial Video Generation Models}
To further assess practical generalization, we evaluate our method on three commercial closed-source video generation models, Veo 3.1\cite{veo3}, Runway 4.5\cite{runway}, and Seedance 2.5\cite{jimeng2025}. Compared with the open-source models above, these commercial models offer higher generation quality, while their internal architectures remain undisclosed. This setting provides a more realistic and challenging evaluation of plagiarism detection and temporal localization. To construct the evaluation pairs, we use a classic cinematic shot as the reference for each commercial model and design text prompts to imitate its camera motion while changing the scene content, yielding visually distinct query videos with similar motion patterns.

\subsubsection{Plagiarism Detection}
As shown in Fig. \ref{commercial_detection}, the compact distributions across the three commercial models demonstrate that our method maintains stable detection performance, indicating good generalization to high-quality videos generated by closed-source models. The qualitative examples in Fig.~\ref{visual_results_close} further show that our method captures the dominant motion correspondences between cinematic references and their generated imitations despite variations in trajectory and timing.

However, the overall performance is slightly lower than that on the open-source camera motion generation models. This may be because commercial models are provided with relatively coarse camera-motion prompts, leading them to capture the overall semantics of the intended camera movement rather than reproduce its precise trajectory. Such deviations weaken the motion correspondence between the reference and query videos, making plagiarism detection more challenging.

\subsubsection{Temporal Localization}
Beyond plagiarism detection, we further evaluate temporal localization on the three commercial models. As shown in Fig.~\ref{visual_results_close}, we present three representative examples involving arc, tracking, and pedestal shots. The generated videos reproduce the camera movements of their cinematic references while featuring distinct visual content. The filmstrip visualizations show the temporal evolution of both videos, while the confidence heatmaps illustrate the frame-wise localization responses, with ground-truth intervals indicated below. Despite substantial scene differences, our method produces clear localization responses around the ground-truth regions in both videos, demonstrating its effectiveness under closed-source generation settings.

The heatmaps also reveal temporal variations between the reference and query videos, mainly caused by stretching or compression of the generated motion. Despite minor deviations near the temporal boundaries, the predicted responses generally align well with the ground-truth intervals, demonstrating the robustness of our method in localizing reused camera motion under temporal variations.

\begin{figure*}[t]
\centering
\includegraphics[width=\textwidth]{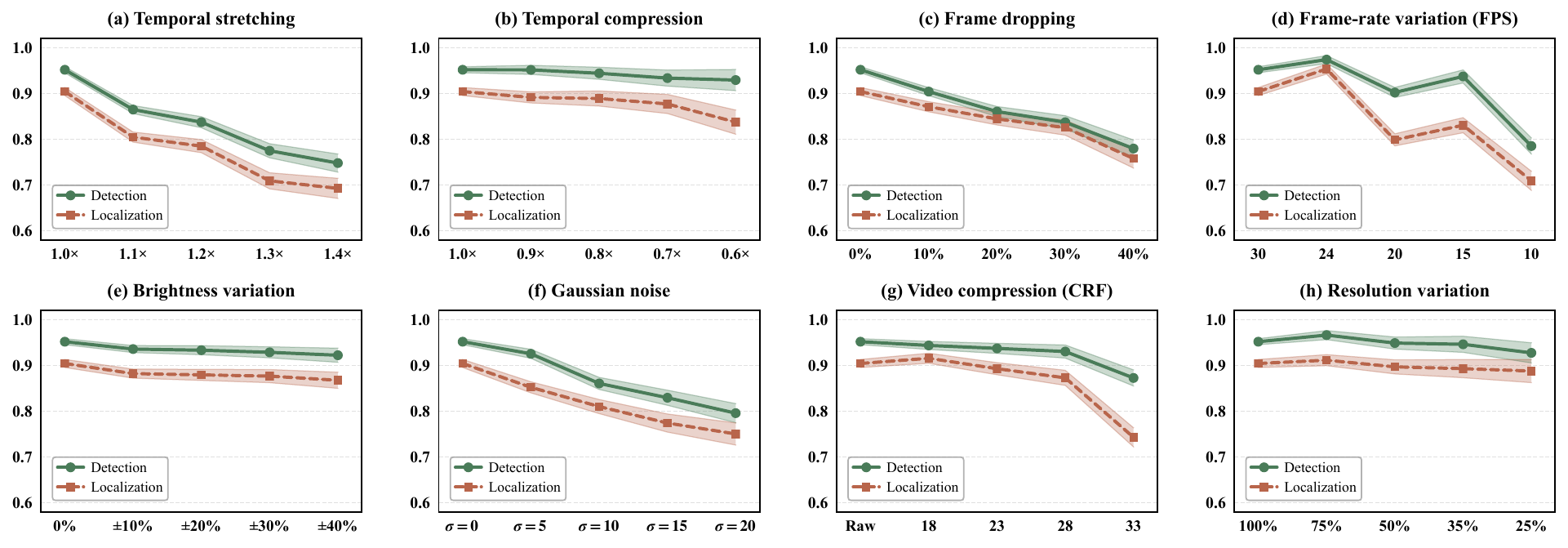}
\caption{Robustness of our method against eight attacks on query videos: temporal stretching/compression, frame dropping, frame-rate variation, brightness variation, Gaussian noise, video compression, and resolution variation. Detection F1-score and localization mIoU are reported across attack intensities.}
\label{robustness}
\end{figure*}

\subsection{Robustness to Video Degradations}
Since videos may undergo various temporal alterations and visual degradations during transmission, we evaluate the robustness of our method under two types of distortions: temporal and visual. Temporal distortions include stretching, compression, frame dropping, and frame rate variation, while visual distortions involve brightness changes, Gaussian noise, video compression, and resolution variation. We evaluate both plagiarism detection and temporal localization under these distortions. The shaded regions around the curves indicate the standard deviation across three repeated runs.

As shown in Fig.~\ref{robustness} (a)–(d), both detection and localization performance decline as temporal attacks intensify, highlighting the sensitivity of our method to temporal distortions. Frame dropping and frame-rate variation cause more pronounced degradation, particularly in localization. Specifically, frame dropping disrupts motion continuity by removing temporal information, while frame-rate variation alters temporal sampling, affecting motion estimation and alignment. Temporal stretching also leads to noticeable degradation, whereas temporal compression has a relatively milder effect. Notably, localization performance generally declines faster than detection performance, indicating that temporal boundary estimation is more sensitive to temporal distortions. Nevertheless, our method maintains reasonable performance under moderate attacks, demonstrating its robustness to temporal variations.

The effects of visual attacks in Fig.~\ref{robustness} (e)–(h) vary across degradation types. Brightness variation has little impact on either task, indicating that our method is relatively insensitive to illumination changes. In contrast, Gaussian noise and video compression cause more pronounced performance drops by obscuring local visual details and impairing optical flow estimation. These results suggest that preserving fine-grained visual information is important for reliable motion representation and matching. Overall, our method tolerates moderate appearance changes but remains more sensitive to degradations that directly affect motion estimation.

\begin{table}[t]
\centering
\small
\caption{computational cost breakdown of our method for 128-frame videos, including runtime and peak gpu memory consumption.}
\label{tab:computational_efficiency}
\setlength{\tabcolsep}{1mm}
\renewcommand{\arraystretch}{1.2}

\resizebox{\columnwidth}{!}{%

\begin{tabular}{lllcc}
\toprule
Component &
Input &
Output &
Runtime (s) &
Memory (GB) \\
\midrule
Flow Extraction
& Video frames
& Optical flow
& $3.042$
& $4.97$ \\

Representation
& Optical flow
& Motion features
& $11.13$
& $114.48$ \\

Video Matching
& Motion features
& Matching scores
& $0.002$
& $0.89$ \\

Detection
& Matching scores
& Probability
& $0.001$
& $0.82$ \\

Localization
& Matching scores
& Intervals
& $0.006$
& $0.87$ \\

\midrule
\textbf{Total}
&
&
& $\mathbf{14.18}$
& $\mathbf{114.48}$ \\
\bottomrule
\end{tabular}
}
\end{table}

\subsection{Computational Cost Analysis}
We evaluate the computational efficiency of our method by measuring the runtime and GPU memory usage of each component. All measurements are conducted on a pair of 128-frame videos using an NVIDIA H200 GPU. Table~\ref{tab:computational_efficiency} reports the computational cost of five stages: optical flow extraction, motion representation construction, cross-video matching, plagiarism detection, and temporal localization, along with the total runtime and peak GPU memory usage.

As shown in Table~\ref{tab:computational_efficiency}, motion representation construction incurs the highest runtime and memory consumption, followed by optical flow extraction, reflecting the computational cost of deriving motion features from optical flow. In contrast, the remaining three components introduce relatively little overhead. Overall, although most of the computational cost is concentrated in feature extraction and motion representation construction, the subsequent stages remain lightweight, resulting in a relatively low computational cost for detecting and localizing motion plagiarism in a 128-frame video.

\subsection{Ablation Study}
We conduct ablation studies to evaluate the contributions of the key components of our method: the divergence-augmented motion representation, the training pair construction based on sample difficulty in CineFlow++, and the design choices of the cross-video motion matching module. We assess their contributions to plagiarism detection and temporal localization.

\begin{table}[t]
\centering
\small
\caption{ablation study of different motion representations across camera motion types.}
\label{tab:ablation_motion}
\setlength{\tabcolsep}{0.9mm}
\renewcommand{\arraystretch}{1.2}

\resizebox{\columnwidth}{!}{%
\begin{tabular}{lcccc}
\toprule
Representation &
Translation F1 &
Rotation F1 &
Zoom F1 &
Overall F1 \\
\midrule
Optical Flow & $0.9334$ & $0.8266$ & $0.7147$ & $0.8249$ \\
Flow + Vorticity & $\mathbf{0.9506}$ & \underline{$0.9391$} & $0.7453$ & $0.8783$ \\
Flow + Divergence & $0.8980$ & $0.8413$ & \underline{$0.8804$} & $0.8732$ \\
\textbf{Full Representation} & \underline{$0.9394$} & $0.9326$ & $\mathbf{0.9261}$ & $\mathbf{0.9327}$ \\
\bottomrule
\end{tabular}
}
\end{table}

\subsubsection{Effect of Motion Representation}
We first compare four motion representation configurations based on optical flow, vorticity, and divergence across three camera motion types: translation, rotation, and zoom. The ablation study aims to assess the contribution of each motion cue and the benefit of combining them for plagiarism detection.

We use F1-score to measure detection performance across different camera motion types. As shown in Table~\ref{tab:ablation_motion}, the different representations exhibit distinct strengths. Optical flow provides a basic description of motion and performs well on translational movements. Vorticity enhances the representation of rotational motion, while divergence provides additional cues for zoom movements. These results suggest that vorticity and divergence capture complementary motion patterns beyond those represented by optical flow alone. By integrating all three cues, our full representation achieves more balanced detection performance across camera motion types, demonstrating their complementary contributions.

\begin{table}[t]
\centering
\small
\caption{ablation study on training pair difficulty levels.}
\label{tab:ablation_difficulty}
\setlength{\tabcolsep}{0.9mm}
\renewcommand{\arraystretch}{1.2}

\resizebox{\columnwidth}{!}{%
\begin{tabular}{lccccccc}
\toprule
\multirow{2}{*}[-0.5ex]{Configuration} &
\multirow{2}{*}[-0.5ex]{Samples} &
\multicolumn{4}{c}{Detection} &
\multicolumn{2}{c}{Localization} \\
\cmidrule(lr){3-6}
\cmidrule(lr){7-8}
& & Precision & Recall & F1 &
AUROC & Seg-F1 & mIoU \\
\midrule
Easy Samples & $20,000$ & $0.7657$ & $0.7930$ & $0.7791$ & $0.7002$ & $0.6112$ & $0.7259$ \\
+ Hard Negatives & $10,000$ & \underline{$0.9059$} & \underline{$0.8423$} & \underline{$0.8729$} & \underline{$0.9183$} & $0.6689$ & $0.8155$ \\
+ Hard Positives & $10,000$ & $0.8451$ & $0.8202$ & $0.8325$ & $0.8257$ & \underline{$0.7612$} & \underline{$0.8970$} \\
Full Configuration & $40,000$ & $\mathbf{0.9327}$ & $\mathbf{0.9717}$ & $\mathbf{0.9518}$ & $\mathbf{0.9865}$ & $\mathbf{0.9042}$ & $\mathbf{0.9257}$ \\
\bottomrule
\end{tabular}
}
\end{table}

\subsubsection{Effect of Training Pair Difficulty Levels}
We investigate the effect of training pair difficulty on plagiarism detection and temporal localization. Specifically, we construct four training configurations by varying the inclusion of hard positives and hard negatives, while retaining easy samples in all configurations. Hard positives consist of shorter camera-motion plagiarism segments, whereas hard negatives share similar camera motion styles but originate from distinct motion instances. This ablation examines the respective contributions of these challenging samples to detection and localization.

As shown in Table~\ref{tab:ablation_difficulty}, incorporating hard negatives improves plagiarism detection, particularly in Precision and AUROC, suggesting that challenging negative pairs help the model better distinguish genuine camera motion reuse from similar motion styles and reduce false positives. In contrast, hard positives yield greater improvements in temporal localization, as shorter plagiarism segments encourage the model to capture fine-grained temporal correspondences. Combining both types of challenging samples achieves the best overall performance, demonstrating their complementary benefits.

\begin{table}[t]
\centering
\small
\caption{ablation study of components in the cross-video motion matching module.}
\label{tab:ablation_matching}
\setlength{\tabcolsep}{0.8mm}
\renewcommand{\arraystretch}{1.2}

\resizebox{\columnwidth}{!}{%
\begin{tabular}{lccc|ccc}
\toprule
\multirow{2}{*}[-0.5ex]{Configuration} &
\multicolumn{3}{c|}{Matching Components} &
\multirow{2}{*}[-0.5ex]{F1} &
\multirow{2}{*}[-0.5ex]{Seg-F1} &
\multirow{2}{*}[-0.5ex]{mIoU} \\
\cmidrule(lr){2-4}
& 3$\times$3 Conv
& Deformable Conv
& Residual
& & & \\
\midrule
Cosine Similarity
& & & & $0.6647$ & $0.6571$ & $0.6748$ \\

+ Local Aggregation
& \checkmark & & & $0.8026$ & $0.7186$ & $0.7654$ \\

+ Deformable Matching
& \checkmark & \checkmark & & \underline{$0.9063$} & \underline{$0.8709$} & \underline{$0.8303$} \\

Full Matching Module
& \checkmark & \checkmark & \checkmark
& $\mathbf{0.9518}$ & $\mathbf{0.9042}$ & $\mathbf{0.9257}$ \\
\bottomrule
\end{tabular}
}
\end{table}

\subsubsection{Effect of Components in the Motion Matching Module}
We investigate the contributions of individual components in the cross-video motion matching module. Starting from a pairwise cosine similarity matrix, we progressively add a $3\times3$ convolution for local similarity aggregation, a deformable convolution to handle temporal misalignment, and a residual connection to preserve original matching cues. We compare different configurations to assess the contribution of each component to reliable cross-video motion matching.

As shown in Table~\ref{tab:ablation_matching}, the $3\times3$ convolution improves the modeling of local motion correspondences. The deformable convolution further enhances matching under temporal misalignment and varying motion speeds. The residual connection provides additional gains by retaining original similarity cues during feature transformation. The full matching module achieves the best overall performance, validating the effectiveness of the combined design.

\section{Conclusion}
\label{sec:conclusion}
This paper extends CineGuard to address camera-motion plagiarism detection and temporal localization in generative videos. Specifically, we introduce a refined plagiarism criterion to distinguish genuine camera motion reuse from mere motion-style similarity, and enrich the motion representation by incorporating divergence alongside optical flow and vorticity. We further introduce a cross-video temporal matching method to detect partial plagiarism and localize the corresponding segments in both reference and query videos. To support these extensions, we expand CineFlow into CineFlow++ with more diverse training pairs and temporal annotations. Experiments on open-source and commercial video generation models demonstrate the effectiveness and generalizability of our method in detection and localization. Robustness evaluations, computational analysis, and ablation studies further validate its reliability and practical applicability for protecting camera motion as a creative asset.

\bibliographystyle{IEEEtran}
\bibliography{main.bib}

% \begin{IEEEbiography}
% [{\includegraphics[width=1in,height=1.25in,clip,keepaspectratio]{author1.jpg}}]
% {Author One}
% Biography of the first author.
% \end{IEEEbiography}

% \begin{IEEEbiography}
% [{\includegraphics[width=1in,height=1.25in,clip,keepaspectratio]{author2.jpg}}]
% {Author Two}
% Biography of the second author.
% \end{IEEEbiography}

% \vfill

\end{document}